\documentclass[11pt]{article}

\usepackage[T1]{fontenc}
\usepackage[utf8]{inputenc}
\usepackage{lmodern}
\usepackage[a4paper,margin=2.6cm]{geometry}
\usepackage{amsmath,amssymb,amsthm}
\usepackage{booktabs}
\usepackage{tabularx}
\usepackage{enumitem}
\usepackage[section]{placeins}
\usepackage{xcolor}
\usepackage{listings}
\usepackage{tikz}
\usetikzlibrary{arrows.meta,positioning}
\definecolor{atlasWaiting}{RGB}{236,236,236}
\definecolor{atlasPartial}{RGB}{253,224,150}
\definecolor{atlasCovered}{RGB}{176,222,170}
\definecolor{atlasGap}{RGB}{244,170,165}
\usepackage{pdfpages}
\usepackage[hidelinks]{hyperref}
\usepackage{url}

\newif\iffinal \finaltrue

\lstdefinelanguage{lean}{
  morekeywords={def,theorem,lemma,Prop,fun,by,have,show,from,let,in,where},
  sensitive=true,
  morecomment=[s]{/-}{-/},
  morecomment=[l]{--},
  morestring=[b]",
}
\newtheorem*{principle}{Principle}
\title{The Riemann Proof Atlas:\\[2pt]
\large organising a distributed human audit of a Lean~4 development\\ that targets Mathlib's Riemann hypothesis}
\author{Ahmad Hassanat\\[2pt]\small Faculty of Information Technology, Mutah University, Al-Karak, Jordan\\\small\href{mailto:hasanat@mutah.edu.jo}{\texttt{hasanat@mutah.edu.jo}}}
\date{Version 2, 18 December 2026}

\begin{document}
\maketitle

\begin{abstract}
In November 2026 Levent Alpöge announced a proof of the Riemann hypothesis found working with
Claude, together with a Lean formalisation of about 17.4 million lines. Luke Sernau and
colleagues at Anthropic have since released a readable rewrite of that proof whose Lean text was
written by Claude: about 300{,}000
lines of code (477{,}000 including comments) that compile against Mathlib and prove Mathlib's
\texttt{RiemannHypothesis} using only Lean's three standard axioms. Kernel checking settles
whether each step follows formally from the definitions. It does not by itself give the
mathematical community a human understanding of the argument, nor a check that the formal
statement and its definitions say what is intended, and the readable edition is still far longer
than one person can review. This paper describes the \emph{Riemann Proof Atlas}, an open
infrastructure for dividing that review among many mathematicians. A Lean metaprogram extracts the
dependency graph of the headline theorem from the compiled environment; the 802 source files it
reaches, each under 1{,}500 lines, become review units, together with one further unit that asks
whether the formal statement says the classical Riemann hypothesis. Reviews are filed as GitHub
issues, or sent by email and filed on the reviewer's behalf, and recorded in a public register;
a unit meets the register's threshold after approvals from two distinct reviewers with no open
gap, and status rolls up a curated 16-step reading map that follows Michael Rubinstein's outline.
We report our reproduction of the build and axiom check and describe the review protocol, an
audit certificate that ties the reviews to the pinned code, and their limits. This second version
reports the pilot: by 18 December 2026 nine approvals of six units had been filed by five named
reviewers, and three units, including the one on the formal statement, had met the threshold
(3 of 803). We also address openly two objections raised against kernel-checked proofs of this
kind: that intermediate predicates may be vacuous, and that a piecewise human check of a
machine proof adds nothing. Lean kernel-checked. The Atlas's structured human audit is pending.
We invite analytic number theorists, specialists in automorphic forms and Lean users to take part.
\end{abstract}

\section{Introduction}\label{sec:intro}

A formal proof checked by the Lean kernel~\cite{lean4} answers one precise question: does the
stated proposition follow, by the rules of Lean's type theory and the axioms in use, from the
definitions in the library? It does not answer two other questions that matter to
mathematicians. The first is whether the formal proposition, read through its definitions, is
the theorem one cares about. The second is whether there is a human-comprehensible argument
behind the proof: one that mathematicians can learn, teach, generalise, and integrate into the
rest of the subject.

These questions are pressing for the Lean development announced by Levent
Alpöge~\cite{alpoge-remark}, which he describes as a proof of the Riemann hypothesis found
working with Claude, on 20 November 2026. His original archive contains 175{,}187 Lean files and
17{,}374{,}215 lines~\cite{verif-original,verif-short}. Luke Sernau and colleagues at Anthropic released a
readable rewrite of the proof~\cite{grh-lean,rubinstein-page} on 25 November 2026, whose Lean text was written by Claude; its
\texttt{grh/} edition has 803 files and about 300{,}000 lines of code, or about 477{,}000
lines counting comments and blank lines~\cite{verif-short}. The
rewrite follows Alpöge's method and carries parts of the original over. It is not an independent
second proof. Michael Rubinstein has written a 45-page outline of the shortened
proof~\cite{rubinstein-outline} and a longer guide to the original argument specialised to the
zeta function~\cite{rubinstein-zeta}, and maintains a project page that collects the expositions
and verification records~\cite{rubinstein-page}.

Even the readable edition is far beyond what a single reviewer can check. This paper describes the
\emph{Riemann Proof Atlas}~\cite{atlas-repo,atlas-site}, which divides the review into units that
one person can check in a sitting, records each review publicly, and computes how much of the
argument above any point has met a review threshold. We are auditing the argument as presented in
Anthropic's readable rewrite of Alpöge's proof.

\paragraph{Status, stated plainly.}
Lean kernel-checked. The Atlas's structured human audit is pending. Nothing in this paper asserts
that the Riemann hypothesis has been proved, accepted, or confirmed by the Atlas. A green status
on the Atlas means only that the register's review threshold has been met for that unit or step.
Wider acceptance is a matter for the mathematical community.

\paragraph{Contributions.}
\begin{enumerate}[nosep]
  \item A decomposition of the readable edition into 803 review units, derived from a dependency
        graph extracted from the compiled Lean environment (\S\ref{sec:method}).
  \item A public review register on GitHub with a two-approval threshold, gap reporting and
        resolution, and coverage that rolls up a reading map from the leaves to the root
        (\S\ref{sec:register}).
  \item An independent reproduction of the build and axiom report for the pinned edition, with a
        precise statement of the trusted base (\S\ref{sec:target}, \S\ref{sec:build}).
  \item An audit certificate: a reproducible script that hashes the pinned code, checks that the
        review units are exactly the files the theorem uses, and aggregates the register into one
        fingerprinted statement of what has been reviewed (\S\ref{sec:certificate}).
  \item The results of a first pilot: a newcomer's test of the review loop, plain-mathematics notes
        for 31 units, and nine filed approvals of six units by five named reviewers, with what they
        taught us about the protocol (\S\ref{sec:pilot}).
  \item An open discussion of objections to the approach, and a checklist for vacuous definitions
        and hypotheses that every review now applies (\S\ref{sec:objections}).
  \item An open invitation and an authorship policy for the completed audit (\S\ref{sec:join}).
\end{enumerate}

\section{The object under audit}\label{sec:object}

\paragraph{Provenance and credit.}
The proof is Levent Alpöge's, with Claude~\cite{alpoge-remark}. The readable edition audited here is
a rewrite of Alpöge's proof whose Lean text Claude wrote. It was released by Luke Sernau and colleagues
at Anthropic~\cite{rubinstein-page}, and is \textcopyright~Anthropic, PBC, under the Apache~2.0
licence~\cite{grh-lean}. Michael Rubinstein's outline~\cite{rubinstein-outline}
supplies the route that the Atlas's reading map follows; the step summaries on the Atlas were
written for the Atlas and are not his. The Atlas links to the readable edition and does not copy it.

\paragraph{Pins.}
All Atlas material refers to one source revision and one library revision.

\begin{center}
\begin{tabularx}{\linewidth}{@{}lX@{}}
\toprule
Proof source & \url{https://github.com/lsernau/grh-lean}, directory \texttt{grh/}\\
Commit & \texttt{72fead102f663d5c7a407964a13dc0cf9d977207}\\
Lean toolchain & Lean 4.35.0 (commit \texttt{eb6cafb7})\\
Mathlib & \texttt{56a005855ea17e0b0958f73ec801ae140b0a1679}\\
Headline theorem & \texttt{riemannHypothesis : RiemannHypothesis} in \texttt{src/Main.lean}, line 5\\
Atlas repository & \url{https://github.com/ahmadhassant/riemann-proof-atlas}, tag
  \texttt{paper1-v2} (version~1 of this paper: tag \texttt{paper1-v1})\\
\bottomrule
\end{tabularx}
\end{center}

\paragraph{Size.}
Table~\ref{tab:size} compares the two editions, using the counts published with the upstream
verification~\cite{verif-short}. Our own count over the 802 files reached from the root
(\S\ref{sec:method}) is 476{,}878 lines, of which 299{,}752 are code; the difference is the one
unreached file.

\begin{table}[htbp]
\centering
\begin{tabular}{@{}lrr@{}}
\toprule
 & Original archive & Readable edition (\texttt{grh/})\\
\midrule
Lean files / modules & 175{,}187 & 803\\
Lines & 17{,}374{,}215 & 477{,}124\\
Lines of code & 15{,}531{,}759 & 299{,}902\\
Lean version & 4.33.1 & 4.35.0\\
Mathlib commit & \texttt{0df444a3} & \texttt{56a00585}\\
\bottomrule
\end{tabular}
\caption{The two editions. The Atlas audits only the readable edition.}\label{tab:size}
\end{table}

\paragraph{Scope.}
Alpöge's announcement and the readable edition also state results for Dirichlet
$L$-functions (generalised Riemann hypothesis for Dirichlet characters). The initial audit
targets only the classical Riemann hypothesis, the root \texttt{riemannHypothesis}. Any later claim
about the Dirichlet theorems would require explicit review coverage of their statements and of
the additional argument that reaches them.

\section{The formal target and the trusted base}\label{sec:target}

\subsection{What the theorem states}
The headline theorem has type \texttt{RiemannHypothesis}, a definition in Mathlib. At the pinned
Mathlib commit it reads, verbatim (\texttt{Mathlib/NumberTheory/LSeries/RiemannZeta.lean}, line 185):

\begin{lstlisting}
/-- A formal statement of the **Riemann hypothesis** – constructing a term of this type is worth a
million dollars. -/
@[wikidata Q205966]
def RiemannHypothesis : Prop :=
  ∀ (s : ℂ) (_ : riemannZeta s = 0) (_ : ¬∃ n : ℕ, s = -2 * (n + 1)) (_ : s ≠ 1), s.re = 1 / 2
\end{lstlisting}

Here \texttt{riemannZeta} is defined (line 121) as \texttt{hurwitzZetaEven 0}. Mathlib proves at the
same commit that it agrees with the Dirichlet series when the real part exceeds one
(\texttt{zeta\_eq\_tsum\_one\_div\_nat\_cpow}, line 207), that it is complex-differentiable away
from $s=1$ (\texttt{differentiableAt\_riemannZeta}, line 139), and that it vanishes at
$-2,-4,\dots$ (\texttt{riemannZeta\_neg\_two\_mul\_nat\_add\_one}, line 173). Lean functions are total,
so Mathlib assigns $\zeta(1)$ a finite placeholder value; the hypothesis $s\neq 1$ excludes it.

Our reading is that the proposition says: every zero of the Riemann zeta function other than the
trivial zeros has real part $1/2$. This reading is the subject of the first pilot unit
(\S\ref{sec:pilot}), in which reviewers assess the correspondence in a named attestation (name and
affiliation). Two reviewers have now approved it (\S\ref{sec:pilot}), so the unit meets the
register's threshold; a third review is under way, and we continue to seek the signature of an
analytic number theorist. The root of the Atlas cannot meet its review threshold without that unit.

\subsection{What the machine checks rely on}
Trusting the kernel-checked result requires trusting:
\begin{enumerate}[nosep]
  \item the Lean~4.35.0 kernel;
  \item the definitions in Mathlib at commit \texttt{56a0058} on which the theorem statement
        depends, in particular \texttt{RiemannHypothesis}, \texttt{riemannZeta} and what they
        unfold to (Mathlib's own proofs are kernel-checked with everything else);
  \item the axioms \texttt{propext}, \texttt{Classical.choice} and \texttt{Quot.sound}, which are
        the only axioms reported by \texttt{\#print axioms} for the headline theorems.
\end{enumerate}
Our build (\S\ref{sec:build}) elaborated and kernel-checked every declaration of the 803 project
files; Mathlib itself was taken as prebuilt files from the Mathlib cache, so we did not re-check
Mathlib locally. A full kernel replay and the independent checkers were run upstream, not by us. For the readable edition, Andrew Sutherland reports that
\texttt{lake comparator -{}-paranoid} was accepted by Lean's default and paranoid kernels and by the
independent checkers nanoda, lean4lean, con-leche and con-ron~\cite{verif-short}. For the original
archive, Rubinstein reports a kernel replay of every module and a check of 1{,}484{,}729 declarations
by nanoda with no type-checker errors~\cite{verif-original}.

\section{Method: from one theorem to 803 review units}\label{sec:method}

\subsection{Dependency graph}
The graph is produced in two stages.

\emph{Extraction.} A Lean metaprogram, \texttt{scripts/DepGraph.lean}, runs in the compiled
environment of the pinned build. It starts from all five headline theorems
(\texttt{riemannHypothesis}, \texttt{riemannZeta\_eq\_zero\_re},
\texttt{LFunction\_ne\_zero\_of\_half\_lt\_re}, \texttt{LFunction\_eq\_zero\_re},
\texttt{LFunction\_eq\_zero\_re\_of\_isPrimitive}). For each project declaration it reaches (modules
\texttt{Lib.*}, \texttt{New.*}, \texttt{Statements}, \texttt{Main}) it records every constant
referenced by its type and its value, and continues from those. A constant outside the project
(Mathlib, Lean core, Batteries) is recorded as an external leaf and not expanded, so the graph says
nothing about dependencies inside Mathlib.

\emph{Processing.} A script, \texttt{scripts/graph.py}, folds compiler-generated auxiliary
declarations (match helpers, equation lemmas, private names and similar) into the named declaration
they belong to, keeps only edges between distinct named project declarations, and groups
declarations by source file.

The Atlas audits only what the Riemann hypothesis uses. We therefore also traversed the processed
graph from \texttt{riemannHypothesis} alone. It reaches the same 802 source files as the five-root
graph, so the review units are the same whichever root is used; the remaining file,
\texttt{New.Spanning.RemainingTerms.Denominators}, is used by none of the five theorems.
Table~\ref{tab:graph} gives the counts at each stage.

\begin{table}[htbp]
\centering
\small
\begin{tabular}{@{}llrr@{}}
\toprule
Stage & Count & Five roots & RH root only\\
\midrule
Extraction & project nodes (with auxiliary) & 49{,}823 & 49{,}815\\
           & external leaves (not expanded) & 31{,}935 & 31{,}935\\
Processing & named project declarations & 28{,}161 & 28{,}153\\
           & edges between named project declarations & 471{,}261 & 471{,}246\\
           & source files & 802 of 803 & 802 of 803\\
\bottomrule
\end{tabular}
\caption{Dependency graph of the pinned build. The extraction counts are raw output of
\texttt{DepGraph.lean}; the processing counts are after \texttt{graph.py} folds auxiliary
declarations into their owners. The Atlas's published summary gives the five-root figures.}\label{tab:graph}
\end{table}

\paragraph{Cross-check against imports.} Lean lets a file use only declarations from files it
imports, directly or transitively. We therefore checked every file-to-file edge of the processed
graph against the transitive closure of the \texttt{import} lines of the 803 source files. The
first run found 17 of 14{,}373 edges outside the closure. All came from compiler-generated equation
lemmas, which Lean creates in whichever file first needs them: the processing step had sometimes
assigned a declaration to the file of such a lemma instead of its own file, and had counted
equation lemmas of Mathlib definitions as project declarations. After correcting this, all 14{,}349
file-to-file edges lie within the import closure. The correction changed the declaration and edge
counts in Table~\ref{tab:graph} (from 28{,}266 and 471{,}430) but not the 802 files, the files
under any step of the reading map, or any file's primary step. In the other direction, 35 of the
1{,}733 direct imports between project files are not needed by any recorded reference. The
counts in Table~\ref{tab:graph} are after the correction.

\subsection{Review units}
Each reached file is one review unit. The largest has 1{,}491 lines and the median about 566, so each is a
plausible task for one sitting. For each unit the Atlas lists its title, its declarations, the
project files it uses and is used by, the number of external (Mathlib) constants it references,
and a link to the file at the pinned commit. A further unit, \texttt{statement}, quotes verbatim
from the pinned Mathlib the definitions of \S\ref{sec:target} and the facts that tie
\texttt{riemannZeta} to the classical zeta function. That gives 803 units in total.

A file is the natural unit for a first version: it is a stable identifier, its imports are
explicit, and its size is bounded. It is not always the natural mathematical unit. A file may hold
several unrelated lemmas, and one mathematical argument may span several files. Reviewers can
therefore cite other units in their notes, and the planned written exposition
(\S\ref{sec:rounds}) will be organised by argument rather than by file.

\subsection{Reading map}
Units are hard to review without context. The Atlas therefore also presents a reading map of 16
\emph{proof steps} following Rubinstein's outline~\cite{rubinstein-outline}, each attached to a
single Lean declaration (Table~\ref{tab:steps}). The map is curated by hand; the set of files
under each step is computed from the dependency graph, so a step is reached by every file that
its declaration transitively uses. Two links in the map are expository rather than Lean
dependencies and do not propagate status.

\begin{table}[htbp]
\centering\small
\begin{tabularx}{\linewidth}{@{}llXr@{}}
\toprule
Step & Lean declaration & Summary & Files\\
\midrule
\texttt{rh} & \texttt{riemannHypothesis} & Riemann hypothesis & 802\\
\texttt{reduction} & \texttt{grh} & Exclude zeros off the line & 800\\
\texttt{landau} & \texttt{LFunction\_ne\_zero\_of\_primeRemainder\_le} & Landau's positivity argument & 9\\
\texttt{twists} & \texttt{exists\_entireL\_quadTwist\_ne\_zero} & Choose a zero-free family of twists & 6\\
\texttt{density} & \texttt{zero\_density\_quadTwist} & Count exceptional twists & 6\\
\texttt{prime} & \texttt{eventually\_primeRemainder\_le\_rpow} & Bound the inert-prime remainder & 794\\
\texttt{determinant} & \texttt{star\_inequality} & Compare one Gram determinant & 788\\
\texttt{short} & \texttt{span\_short\_integralRamified\_eq\_top} & A: construct short forms & 389\\
\texttt{index} & \texttt{indexLe\_normalizedPoincare} & A: bound the index & 386\\
\texttt{index-local} & \texttt{indexLe\_of\_mem\_image\_normalizedPoincare} & Control local colength & 386\\
\texttt{span} & \texttt{enough\_forms} & B: find enough independent forms & 459\\
\texttt{spanning} & \texttt{exists\_le\_finrank\_iSup\_range\_normalizedPoincare} & Bound the rank of translated images & 459\\
\texttt{long} & \texttt{integral\_forms\_long} & C: bound the determinant below & 733\\
\texttt{ratio} & \texttt{heightLe\_chainDeterminant\_one\_div} & Bound the height of the chain ratio & 305\\
\texttt{chain-ratio} & \texttt{exists\_chainDeterminant\_one\_div\_eq} & Decompose the chain determinant ratio & 302\\
\texttt{single-lift} & \texttt{exists\_hasSmallRatios\_heightLe\_liftDeterminant\_div} & Bound the determinant ratio of one lift & 706\\
\bottomrule
\end{tabularx}
\caption{The 16 steps of the reading map. ``Files'' is the number of review units the step's
declaration transitively uses. Declarations are given without namespace.}\label{tab:steps}
\end{table}

\paragraph{A bottleneck.} The graph has a narrow waist. The theorem \texttt{New.grh}, in the file
\texttt{New.Reduction.OneSidedBound}, states the half-plane form of the generalised Riemann
hypothesis for Dirichlet $L$-functions (no zeros with $\operatorname{Re}s>1/2$, the pole excepted).
Of the 802 files the root uses, 798 lie strictly beneath this one theorem; the other four are
\texttt{Main}, \texttt{New.Main} (which turns the half-plane statement into zeros on the critical
line), \texttt{Statements} (the formal statements) and \texttt{New.Reduction.OneSidedBound}
itself, whose final step derives \texttt{New.grh} from a one-sided bound on a prime remainder
(the \texttt{prime} step, 794 files). Every handoff from the deep argument to the statement
therefore passes through two small files, which makes them natural first units for review: both
were part of the pilot (\S\ref{sec:pilot}).

Each unit also has a \emph{primary} step, used only for browsing: 457 units are shared
infrastructure reached by several branches (adelic analysis, class field theory, theta
correspondences and similar), and the rest are assigned to the most specific step that reaches
them.

\subsection{What a review checks}
The kernel has already checked every inference. A review asks different questions: is this a
correct and understandable piece of mathematics, and does the formal statement say what the
reading map claims it says? Reviewers are asked to point out definitions that do not mean what
their names suggest, hypotheses that can never be satisfied, and statements weaker than the step
that uses them requires. An approval identifies the declarations covered and explains how the
results follow from their prerequisites. Inputs from other units are reviewed separately; Mathlib
is trusted for the formal build, but the reviewer identifies the mathematical result being used
and checks that its hypotheses hold in the application; results that a file only applies from
the literature are recorded as such.

\paragraph{Vacuity checklist.} The kernel guarantees that each conclusion follows from its
hypotheses and definitions. It cannot tell whether a definition means what its name suggests, or
whether a hypothesis can ever hold. Many of the note questions already ask some of this; we are
now adding the following checklist to the reviewer guide and to every unit note, and a reviewer who
approves is asked to confirm each item for the declarations of the unit (the objections that motivated it are discussed in
\S\ref{sec:objections}).
\begin{enumerate}[nosep,label=V\arabic*.]
  \item \emph{Definitions.} Does each new definition mean what its name and documentation say? In
        particular, is any predicate constantly true or constantly false, or any structure trivially
        inhabited (for example by a zero object or a degenerate witness)?
  \item \emph{Hypotheses.} Can the hypotheses of each main result be satisfied together, in the
        situation where the result is used? A lemma whose hypotheses are contradictory proves
        nothing about the application.
  \item \emph{Junk values.} Where Lean's total functions take a conventional value (division by
        zero, a function at its pole, an unused case), is that value ever used where the
        mathematics would require the genuine one?
  \item \emph{Strength at the handoff.} Is each result stated in at least the strength in which
        the units that use it apply it, and is each result the unit imports used with its
        hypotheses met?
  \item \emph{Trivial witnesses.} Where a proof provides a witness or certificate that is then
        passed on, does anything downstream depend on its content, and if it is trivial, is the
        downstream use still meaningful?
\end{enumerate}

\section{The review register}\label{sec:register}

\subsection{Submitting a review}
Every unit and step on the Atlas has a \emph{Review} button that opens a GitHub issue form with the
target filled in. The reviewer chooses one of: \emph{approve}; \emph{report a gap}; \emph{resolve a
gap} (naming the gap's issue); a \emph{map approval} (round~1, steps only: the sketch matches the
Lean statement and the steps under it); or a \emph{final coverage audit} (round~3, root only). Notes
are required, and the reviewer agrees to publication under CC~BY~4.0 with their name. A review of
the \texttt{statement} unit is in addition a named attestation: the form has a name-and-affiliation
field, and the register rejects such a review if the field is empty. The software checks only that
the field is filled in, not who wrote it.

A GitHub Action validates the issue, stores it as \texttt{reviews/issue-<n>.json}, republishes the
site and closes the issue. The Action re-reads the issue on every edit or label change, so the
stored record always matches the issue as it now stands; the issue \emph{is} the review.
Maintainers remove a record by labelling its issue \texttt{rejected}. A record submitted by pull
request is published only if it matches its source issue exactly. The whole loop was exercised end
to end with two test issues, which were then rejected and do not appear in the register
(\S\ref{sec:pilot}).

Most mathematicians we approached do not use GitHub, so a reviewer may instead answer a unit note's
questions by email. A maintainer then files the review through the same form, with a field
\emph{filed on behalf of} giving the reviewer's name and affiliation. The record gives the
reviewer's answers, verbatim or condensed, and quotes the conclusion and the consent to publication
word for word; the original document or email, with the reviewer's consent and with email
addresses removed, is published beside it in the repository's \texttt{docs/reviews/} folder
(so far for issues \#4 to \#7 and \#11), so that anyone can compare a record with its source. The reviewer is asked to check the published
entry. Only the repository's owner or
collaborators may file on someone's behalf; this is checked when the record is stored and again
when it is published.

\subsection{Threshold and roll-up}
The status of a unit or step on its own is
\begin{itemize}[nosep]
  \item \emph{gap} if it has an open gap report (one without a matching resolution);
  \item \emph{covered} if at least two distinct reviewers have approved it, where a reviewer is
        identified by the signed name of a review filed on someone's behalf and otherwise by the
        GitHub account;
  \item \emph{partial} if it has any review activity; otherwise \emph{waiting}.
\end{itemize}
Only reviews of type \emph{approve} count towards the two approvals; map approvals are recorded but
do not change status. A step's status combines its own status with that of every file its
declaration reaches in the graph and of every sub-step joined to it by a Lean dependency path: any
gap makes the step \emph{gap}, and it is \emph{covered} only if every component is covered. The
root \texttt{rh} additionally requires the \texttt{statement} unit.

Two links in the reading map, from \texttt{short} to \texttt{index} and from \texttt{ratio} to
\texttt{single-lift}, are expository: no Lean dependency path joins the declarations, so status
does not propagate along them. As a result the root's chain of step statuses contains 13 of the 16
steps. The steps \texttt{index}, \texttt{index-local} and \texttt{single-lift} lie outside it;
their own approvals and any gap filed against the step itself do not affect the root, although every
file beneath them is among the 802 files the root requires. The root therefore meets the threshold
exactly when all 802 files, the 13 steps in its chain and the \texttt{statement} unit have. We
checked this against the register code by simulating approvals: with those 816 targets approved the
root is covered, and removing the \texttt{statement} unit or any one of the 13 steps leaves it
partial. A gap on any file shows on every step that reaches it. A gap reported against one of
the three off-chain steps \emph{as a step}, for example against its summary, is shown on that
step but does not reach the root; whether it should is an open design question for the next
version of the register.

\begin{figure}[p]
\centering
\resizebox{\linewidth}{!}{
\begin{tikzpicture}[x=2.85cm,y=-1.65cm,
  box/.style={draw,rounded corners=2pt,align=center,font=\scriptsize,text width=2.45cm,inner sep=2.5pt,line width=0.6pt,execute at begin node={\hyphenpenalty=10000\relax}},
  offchain/.style={dashed},
  lean/.style={-,line width=0.6pt},
  expo/.style={-,dashed,line width=0.6pt},
  info/.style={-,dotted,line width=0.6pt}]
  \node[box,fill=atlasPartial] (landau) at (0,2) {Landau's positivity argument\\\texttt{landau}\\files 1/9 covered};
  \node[box,fill=atlasPartial] (density) at (1,3) {Count exceptional twists\\\texttt{density}\\files 0/6 covered};
  \node[box,fill=atlasPartial] (twists) at (1,2) {Choose a zero-free family of twists\\\texttt{twists}\\files 0/6 covered};
  \node[box,offchain,fill=atlasPartial] (index-local) at (2,6) {Control local colength\\\texttt{index-local}\\files 0/386 covered};
  \node[box,offchain,fill=atlasPartial] (index) at (2,5) {A -- Bound the index\\\texttt{index}\\files 0/386 covered};
  \node[box,fill=atlasPartial] (short) at (2,4) {A -- Construct short forms\\\texttt{short}\\files 0/389 covered};
  \node[box,fill=atlasPartial] (spanning) at (3,5) {Bound the rank of translated images\\\texttt{spanning}\\files 0/459 covered};
  \node[box,fill=atlasPartial] (span) at (3,4) {B -- Find enough independent forms\\\texttt{span}\\files 0/459 covered};
  \node[box,offchain,fill=atlasPartial] (single-lift) at (4,6) {Bound the determinant ratio of one lift\\\texttt{single-lift}\\files 0/706 covered};
  \node[box,fill=atlasPartial] (chain-ratio) at (5,6) {Decompose the chain determinant ratio\\\texttt{chain-ratio}\\files 0/302 covered};
  \node[box,fill=atlasPartial] (ratio) at (4.5,5) {Bound the height of the chain ratio\\\texttt{ratio}\\files 0/305 covered};
  \node[box,fill=atlasPartial] (long) at (4.5,4) {C -- Bound the determinant below\\\texttt{long}\\files 0/733 covered};
  \node[box,fill=atlasPartial] (determinant) at (3.25,3) {Compare one Gram determinant\\\texttt{determinant}\\files 0/788 covered};
  \node[box,fill=atlasPartial] (prime) at (3.25,2) {Bound the inert-prime remainder\\\texttt{prime}\\files 0/794 covered};
  \node[box,fill=atlasPartial] (reduction) at (1.625,1) {Exclude zeros off the line\\\texttt{reduction}\\files 1/800 covered};
  \node[box,fill=atlasPartial] (rh) at (1.625,0) {Riemann hypothesis\\\texttt{rh}\\files 2/802 covered};
  \node[box,fill=atlasCovered] (statement) at (0.575,0) {Does the formal statement say RH?\\\texttt{statement} -- named attestation};
  \node[box,fill=atlasPartial] (library) at (2.675,0) {Shared library\\files 0/457 covered\\(also counted under each step)};
  \draw[lean] (rh.south) -- (reduction.north);
  \draw[lean] (reduction.south) -- (landau.north);
  \draw[lean] (reduction.south) -- (twists.north);
  \draw[lean] (reduction.south) -- (prime.north);
  \draw[lean] (twists.south) -- (density.north);
  \draw[lean] (prime.south) -- (determinant.north);
  \draw[lean] (determinant.south) -- (short.north);
  \draw[lean] (determinant.south) -- (span.north);
  \draw[lean] (determinant.south) -- (long.north);
  \draw[expo] (short.south) -- (index.north);
  \draw[lean] (index.south) -- (index-local.north);
  \draw[lean] (span.south) -- (spanning.north);
  \draw[lean] (long.south) -- (ratio.north);
  \draw[expo] (ratio.south) -- (single-lift.north);
  \draw[lean] (ratio.south) -- (chain-ratio.north);
  \draw[lean] (rh.west) -- (statement.east);
  \draw[info] (rh.east) -- (library.west);
\end{tikzpicture}}

\medskip
\small
\begin{tabular}{@{}l@{\quad}l@{\qquad}l@{\quad}l@{}}
\fcolorbox{black}{atlasWaiting}{\rule{0pt}{0.7em}\hspace{1.2em}} & waiting (no review) &
\fcolorbox{black}{atlasPartial}{\rule{0pt}{0.7em}\hspace{1.2em}} & partial (some reviews)\\[2pt]
\fcolorbox{black}{atlasCovered}{\rule{0pt}{0.7em}\hspace{1.2em}} & covered (threshold met) &
\fcolorbox{black}{atlasGap}{\rule{0pt}{0.7em}\hspace{1.2em}} & open gap\\
\end{tabular}
\caption{The progress tree of the audit, rooted at the Riemann hypothesis. Each box is a step of
the reading map (Table~\ref{tab:steps}), the \texttt{statement} unit, or the shared library;
``files'' counts the review units the step's declaration reaches in the compiled graph and how many
of them have met the threshold. Solid lines are Lean dependencies, along which status propagates.
Dashed lines are exposition links, and dashed boxes are the three steps outside the root's chain
(\S\ref{sec:register}); their files still count toward the root. The shared library's 457 files
are reached by several branches and are also counted under each step that uses them (dotted line).
The human audit is complete in the register's sense when the root box is green; that is a
statement about review activity, not about mathematical correctness.}\label{fig:tree}
\end{figure}
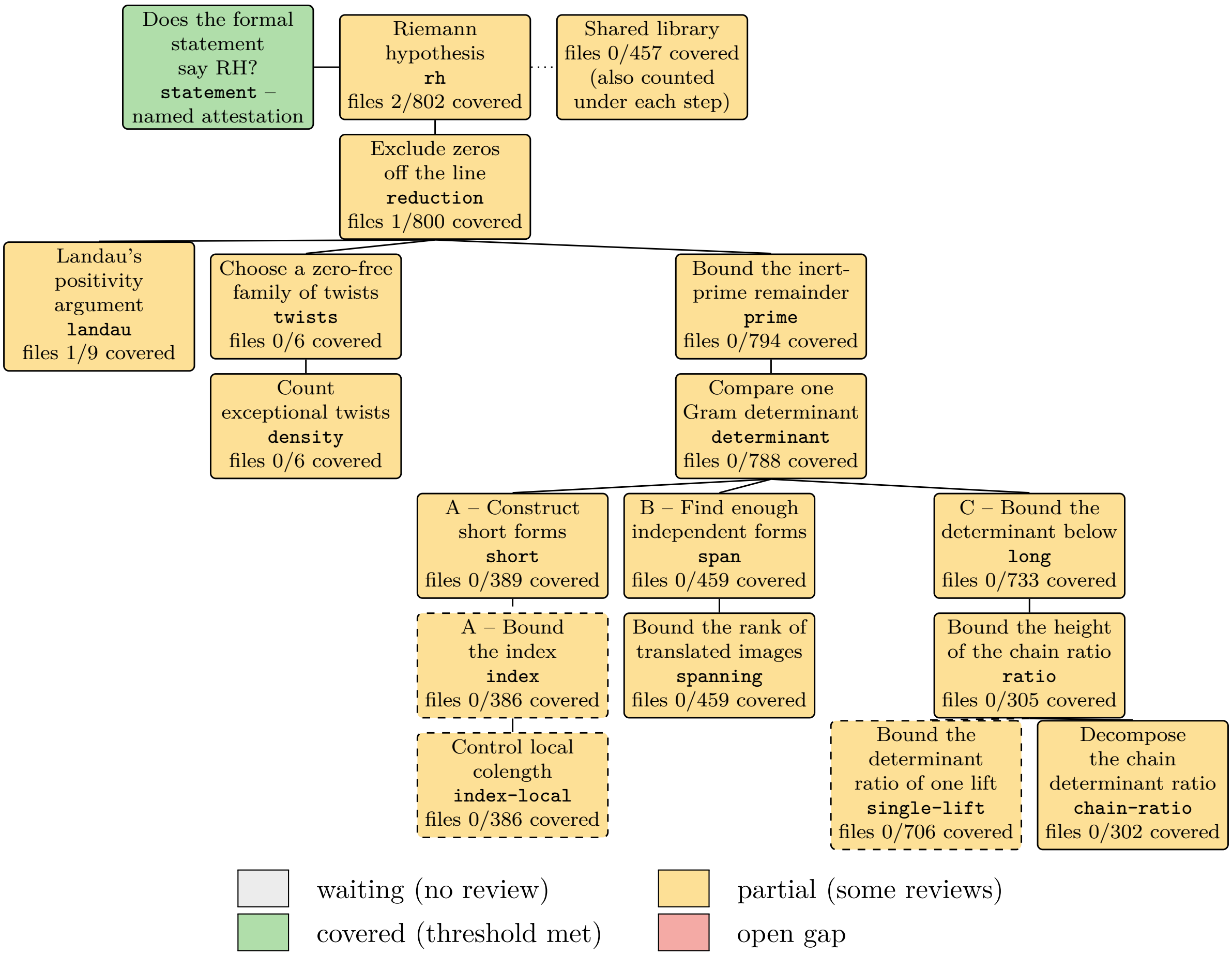

Figure~\ref{fig:tree} shows what remains. It is generated from the Atlas data and the review
register by \texttt{scripts/progress\_tree.py}, which colours each node with the status the register
computes, so the same figure can be regenerated as reviews arrive. In version~1 every node was
waiting. On 18 December 2026 the \texttt{statement} unit is covered, two of the 802 files
(\texttt{New.Main} and \texttt{Lib.Analytic.Landau}) are covered, and the root and the steps
above the reviewed files are partial.

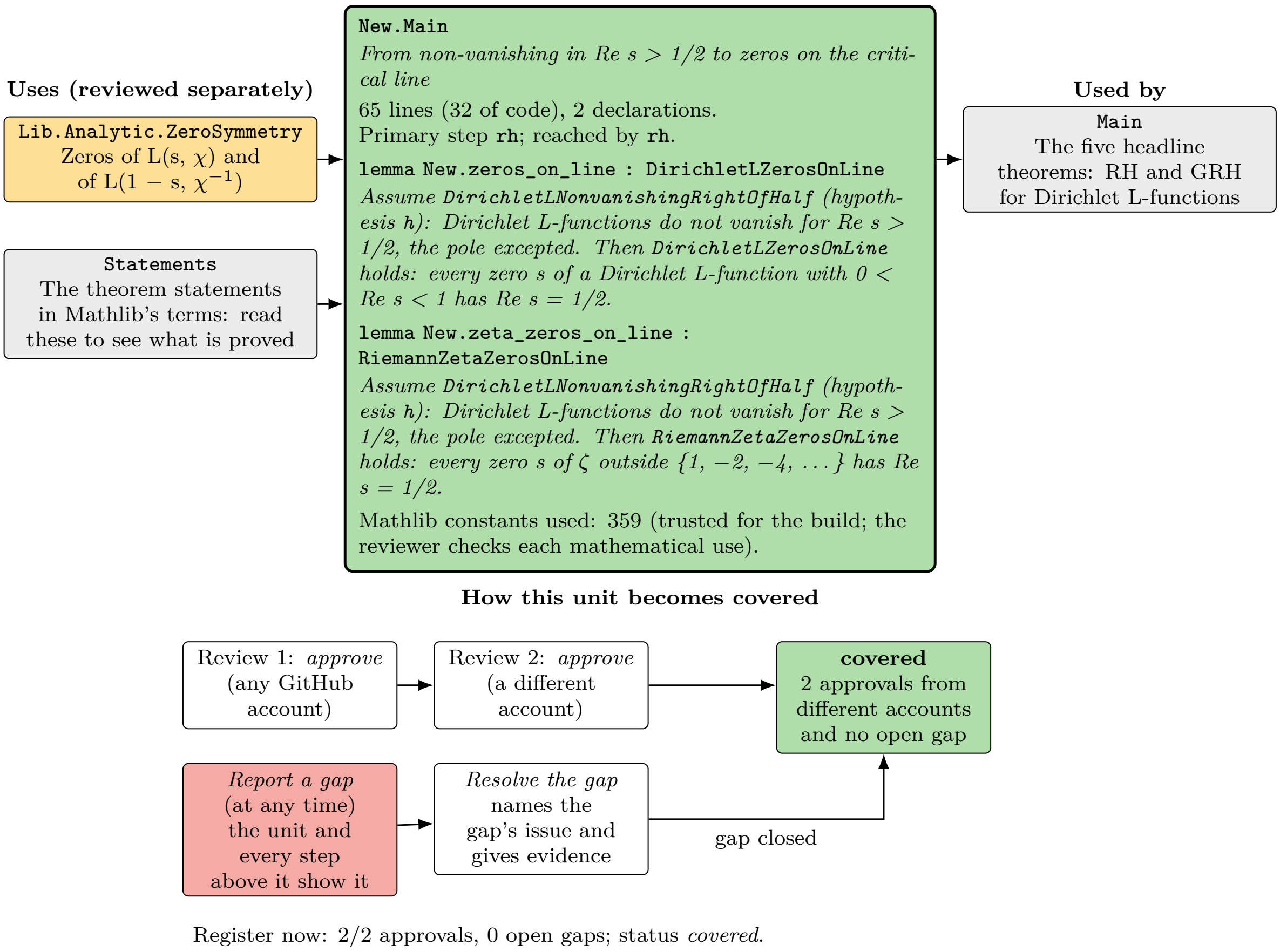
\begin{figure}[p]
\centering
\resizebox{\linewidth}{!}{
\begin{tikzpicture}[
  side/.style={draw,rounded corners=2pt,align=center,font=\scriptsize,text width=3.9cm,inner sep=3pt,execute at begin node={\hyphenpenalty=10000\relax}},
  main/.style={draw,line width=1pt,rounded corners=3pt,align=left,font=\scriptsize,text width=7.4cm,inner sep=5pt},
  flow/.style={draw,rounded corners=2pt,align=center,font=\scriptsize,text width=2.6cm,inner sep=3pt,execute at begin node={\hyphenpenalty=10000\relax}},
  head/.style={font=\scriptsize\bfseries,align=center},
  arr/.style={-{Latex[length=2mm]},line width=0.6pt}]
  \node[main,fill=atlasCovered] (unit) at (0,0) {\textbf{\texttt{New.Main}}\\[1pt]\textit{From non-vanishing in Re s > 1/2 to zeros on the critical line}\\[2pt]65 lines (32 of code), 2 declarations.\\Primary step \texttt{rh}; reached by \texttt{rh}.\\[3pt]\texttt{lemma New.zeros\_on\_line : DirichletLZerosOnLine}\\[1pt]{\itshape Assume \texttt{DirichletLNonvanishingRightOfHalf} (hypothesis \texttt{h}): Dirichlet L-functions do not vanish for Re s > 1/2, the pole excepted. Then \texttt{DirichletLZerosOnLine} holds: every zero s of a Dirichlet L-function with 0 < Re s < 1 has Re s = 1/2.}\\[3pt]\texttt{lemma New.zeta\_zeros\_on\_line : RiemannZetaZerosOnLine}\\[1pt]{\itshape Assume \texttt{DirichletLNonvanishingRightOfHalf} (hypothesis \texttt{h}): Dirichlet L-functions do not vanish for Re s > 1/2, the pole excepted. Then \texttt{RiemannZetaZerosOnLine} holds: every zero s of $\zeta$ outside \{1, $-$2, $-$4, \ldots{}\} has Re s = 1/2.}\\[3pt]Mathlib constants used: 359 (trusted for the build; the reviewer checks each mathematical use).};
  \node[head] at (-6.3,2.6) {Uses (reviewed separately)};
  \node[head] at (6.3,2.6) {Used by};
  \node[side,fill=atlasPartial] (use0) at (-6.3,1.7) {\texttt{Lib.Analytic.ZeroSymmetry}\\Zeros of L(s, $\chi$) and of L(1 $-$ s, $\chi$$^{-1}$)};
  \draw[arr] (use0.east) -- (unit.west |- use0.east);
  \node[side,fill=atlasWaiting] (use1) at (-6.3,-0.2) {\texttt{Statements}\\The theorem statements in Mathlib's terms: read these to see what is proved};
  \draw[arr] (use1.east) -- (unit.west |- use1.east);
  \node[side,fill=atlasWaiting] (by0) at (6.3,1.7) {\texttt{Main}\\The five headline theorems: RH and GRH for Dirichlet L-functions};
  \draw[arr] (unit.east |- by0.west) -- (by0.west);
  \node[flow,anchor=north] (r1) at ([xshift=-4.6cm,yshift=-0.9cm]unit.south) {Review 1: \emph{approve}\\(any GitHub account)};
  \node[flow,anchor=north] (r2) at ([xshift=-1.3cm,yshift=-0.9cm]unit.south) {Review 2: \emph{approve}\\(a different account)};
  \node[flow,anchor=north,fill=atlasCovered] (cov) at ([xshift=3.2cm,yshift=-0.9cm]unit.south) {\textbf{covered}\\2 approvals from different accounts and no open gap};
  \node[flow,anchor=north,fill=atlasGap] (gap) at ([xshift=-4.6cm,yshift=-2.5cm]unit.south) {\emph{Report a gap} (at any time)\\the unit and every step above it show it};
  \node[flow,anchor=north] (res) at ([xshift=-1.3cm,yshift=-2.5cm]unit.south) {\emph{Resolve the gap}\\names the gap's issue and gives evidence};
  \draw[arr] (r1) -- (r2);
  \draw[arr] (r2.east) -- (r2.east -| cov.west);
  \draw[arr] (gap) -- (res);
  \draw[arr] (res.east) -| node[pos=0.25,below,font=\scriptsize] {gap closed} (cov.south);
  \node[head,anchor=south] at ([yshift=0.35cm]r1.north -| unit.south) {How this unit becomes covered};
  \node[font=\scriptsize,align=left,anchor=north west] at ([yshift=-0.25cm]gap.south west) {Register now: 2/2 approvals, 0 open gaps; status \emph{covered}.};
\end{tikzpicture}}
\caption{The smallest box of Figure~\ref{fig:tree}: one review unit, \texttt{New.Main}, generated
from the Atlas data. Centre: the unit's size, its step, and each declaration's statement and
documentation as they appear in the pinned source; the box is coloured by its register status.
Left: the files whose results it uses, which are reviewed as separate units, so the reviewer
checks how their statements are applied rather than their proofs. Right: the file that uses it.
Below: the review path. Two approvals from different reviewers with no open gap make the
unit covered, as \texttt{New.Main} now is; a gap report, which can be filed at any time, marks the unit and every step above
it until a resolution naming the gap is recorded.}\label{fig:unit}
\end{figure}

Figure~\ref{fig:unit} zooms in on the smallest box: one review unit. It is drawn by
\texttt{scripts/unit\_figure.py} from the same data and the pinned source, here for
\texttt{New.Main}, the 65-line file that turns nonvanishing in $\operatorname{Re}s>1/2$ into zeros on
the critical line by the functional equation (the reflection argument of \S\ref{sec:pilot}). The
figure shows what the reviewer sees and checks, the units on either side whose statements it relies
on or serves, and the path by which the unit becomes covered.

\begin{principle}
A covered status records that the register's threshold has been met. It is evidence about
review activity, not a certificate of mathematical correctness.
\end{principle}

\subsection{The audit certificate}\label{sec:certificate}
A register is only as useful as the link between its records and the code they describe. The
script \texttt{scripts/certificate.py} makes that link checkable by anyone. It
\begin{enumerate}[nosep]
  \item reads every unit's file from the commit object of the pinned edition, recomputes each
        file's Git object id from its bytes and records its SHA-256, and checks that every review
        names the pinned revision;
  \item checks that the review units are exactly the files whose declarations the five headline
        theorems use in the compiled graph, plus the \texttt{statement} unit, and that every file
        in the import closure of \texttt{Main} is either a unit or listed as imported but unused;
  \item checks composition: after \texttt{lake build}, \texttt{\#print axioms} on the headline
        theorems may report only \texttt{propext}, \texttt{Classical.choice} and
        \texttt{Quot.sound} (or, with \texttt{-{}-skip-build}, it uses the recorded build report
        and says so);
  \item applies the register's own coverage rule (the same code that drives the site) and writes
        a deterministic manifest of which pinned files were approved, by whom and in which issues,
        with a SHA-256 fingerprint of the manifest; with \texttt{-{}-verify} it also re-reads each
        review from its GitHub issue.
\end{enumerate}
On 18 December 2026 the certificate reports: 802 files hashed; units equal to the 802 used files
plus the \texttt{statement} unit; import closure of \texttt{Main} of 803 files, of which one,
\texttt{New.Spanning.RemainingTerms.Denominators}, is imported but contributes no declaration to
any headline theorem (hence 803 files in the edition but 802 file units); axioms as above (from
the recorded build report); and unit coverage 3 of 803, with fingerprint
\texttt{sha256:fd41302c\ldots0c891}. Its conclusion is the sentence that this paper also uses:
Lean kernel-checked. The Atlas's structured human audit is pending. The certificate states what
was reviewed and that the reviewed pieces make up the whole formal proof. It does not check the
mathematics; that rests on the reviewers' reports. Full unit coverage would still not complete the
audit: the certificate reports the handoff checks and the end-to-end reading of the final
exposition (\S\ref{sec:rounds}) as pending until a final coverage audit is recorded.

\subsection{Rounds}\label{sec:rounds}
The audit is planned in three rounds. Round~1 checks the top-level steps of the reading map and the
handoffs between them. Round~2 checks the detailed branches, the shared lemmas and each application
of a cited result, and resolves reported gaps with evidence. Round~3 audits coverage from the root
and records a final human assessment. Alongside the rounds, the project aims to produce a
continuous written exposition with an evidence trail from each argument to the pinned Lean source;
the completion criteria are set out in the repository's \texttt{CONTRIBUTING.md}.

\section{Build evidence}\label{sec:build}

We rebuilt the pinned readable edition with \texttt{lake exe cache get} followed by
\texttt{lake build}. The first command downloaded 9{,}031 prebuilt Mathlib files from the Mathlib
cache, so Mathlib was not compiled or kernel-checked on our machine; the build elaborated and
kernel-checked the project's own files against it. The build ran on a Windows~10 machine with 8
cores and 34\,GB of RAM,
on 30 November 2026 from 13:46 to 16:41 UTC. Table~\ref{tab:build} summarises the
result; the full record is \texttt{data/build-report.json} in the Atlas repository.

\begin{table}[htbp]
\centering
\begin{tabularx}{\linewidth}{@{}lX@{}}
\toprule
Build & \texttt{lake build}: completed successfully, 9{,}852 jobs, 0 errors\\
Warnings & 10: nine notices that a file imports Mathlib without the module system, and one
           unused-tactic linter warning (\texttt{New/OneLift/ComparisonOperator/ProductsSpan.lean:99})\\
Axioms & \texttt{propext}, \texttt{Classical.choice}, \texttt{Quot.sound} for each of
         \texttt{riemannHypothesis}, \texttt{riemannZeta\_eq\_zero\_re},
         \texttt{LFunction\_ne\_zero\_of\_half\_lt\_re}, \texttt{LFunction\_eq\_zero\_re},
         \texttt{LFunction\_eq\_zero\_re\_of\_isPrimitive}\\
Reading map & For all 16 steps, the declaration was found and \texttt{\#print axioms} reported only
              the three axioms above\\
\bottomrule
\end{tabularx}
\caption{Our reproduction of the pinned build.}\label{tab:build}
\end{table}

This reproduces, on separate hardware, the compile and axiom results already published
upstream~\cite{verif-short}. It is a cache-assisted build, not a full kernel replay: it does not
re-check Mathlib, replay the exported environment, or run any independent checker. For those we rely
on the published verifications~\cite{verif-original,verif-short}, which replayed the whole
environment and ran several independent kernels.

\section{Pilot: first results}\label{sec:pilot}

This section reports the pilot up to 18 December 2026. It reports review activity. Nothing below
is a finding that the mathematics is correct, and three covered units out of 803 is a beginning,
not a result about the proof.

\subsection{An end-to-end test by a newcomer}
On 4 December 2026 a newcomer to the project, who had not seen the Atlas before, used the public
site to open a unit, read it, and file a review through the GitHub form. The automated loop
worked as designed: the Action recorded the review as \texttt{reviews/issue-2.json}, republished the
site, and the review was visible about seven minutes after submission. An earlier maintainer test
(issue~\#1) had exercised the same loop. Both were test reviews and were then rejected; they are not
review records.

The newcomer reported six usability problems, all of which were addressed in the site and form:
\begin{enumerate}[nosep]
  \item the delay before a review appears, and the need for a hard refresh, are now stated on the
        site, in the form and in the bot's reply;
  \item a new review type, \emph{Test only}, lets anyone try the form without creating a record;
  \item selecting a step or file in the tree now scrolls to its content;
  \item all review buttons now carry one name, \emph{Write a review};
  \item the help text for the target field no longer shows internal identifiers;
  \item the coverage panel of each step now says, in a small table, which files must be reviewed
        for it and why (listed under the step, in the shared library, or under a prerequisite step).
\end{enumerate}
The register's tests were extended accordingly.

\subsection{Reaching mathematicians who do not use Lean or GitHub}
Two practical facts shaped the pilot. First, most mathematicians do not read Lean. For the \texttt{statement} unit we therefore wrote a four-page note
in ordinary mathematical language~\cite{pilot-note}. It states Mathlib's definition in classical
notation, lists the Mathlib facts about \texttt{riemannZeta} on which the identification rests,
gives our argument that the formal proposition is equivalent to classical RH (with the treatment
of the pole and the trivial zeros), and ends with six questions for the reviewer; the Lean text
appears only in an appendix. Second, many do not use GitHub. A reviewer guide~\cite{reviewer-guide}
therefore offers two routes into the same public register: by email, where a maintainer files the
review under the reviewer's name and affiliation and publishes the original beside the record
(\S\ref{sec:register}); or through the GitHub form.

\subsection{Unit notes and recruitment}
The note format of the \texttt{statement} unit was reused for other units: a self-contained
account in ordinary notation of what the file proves, which results of other units and of Mathlib
it uses, the argument, a table matching each statement to its Lean declaration and line, and a
short list of questions ending with a signed conclusion and consent to publication under
CC~BY~4.0. By 18 December 2026 we had written notes for 31 units (3 to 7 pages each), chosen first
for the analytic reduction and then for self-contained units in linear algebra, measure theory,
combinatorics, class field theory and representation theory that match the volunteers'
fields. Sixteen are published on the site~\cite{atlas-site}; the rest are sent to reviewers with
the reviewer guide and published as they are reviewed.

Recruitment was by personal email to specialists and by a short survey sent to more than two
thousand mathematicians, asking whether they would review and in which of eight areas. By
18 December 2026, 43 mathematicians, working in 25 countries and territories on five continents,
had reviewed a unit or agreed to review at least one; most do not use
Lean, and most are not number theorists. New volunteers are offered, where possible, a unit that
already has a first reviewer, so that units reach the two-approval threshold. In line with the
community's rules, we did not post AI-drafted text to the Lean Zulip, MathOverflow or similar
forums.

\subsection{Reviews filed}
Table~\ref{tab:reviews} lists every review in the register on 18 December 2026. All nine are
approvals; no gap has been reported. Each reviewer agreed to publication of the review under
CC~BY~4.0 with their name. Appendix~\ref{app:carfi} reproduces David Carfì's original signed
review of the explanatory note for \texttt{Lib.Analytic.EntireLFunction}.

\begin{table}[htbp]
\centering\small
\begin{tabularx}{\linewidth}{@{}r>{\raggedright\arraybackslash}p{0.36\linewidth}>{\raggedright\arraybackslash}Xll@{}}
\toprule
Issue & Unit & Reviewer & Route & Filed\\
\midrule
\#3 & \texttt{statement} & Fausto Galetto, former professor, Politecnico di Torino & email & 5 Dec\\
\#4 & \texttt{New.Main} & Fausto Galetto & email & 9 Dec\\
\#5 & \texttt{Lib.Analytic.Landau} & Emad A. Az-Zo'bi, Mutah University & email & 13 Dec\\
\#6 & \texttt{Lib.Analytic.\allowbreak EntireLFunction} & David Carfì, University of Messina and University of California, Riverside & email & 13 Dec\\
\#7 & \texttt{Lib.Analytic.\allowbreak ZeroSymmetry} & Fausto Galetto & email & 15 Dec\\
\#8 & \texttt{statement} & Abby Lane, independent researcher (Ash \& Lane LLC)$^{*}$ & GitHub & 17 Dec\\
\#9 & \texttt{Lib.Analytic.Landau} & Abby Lane & GitHub & 17 Dec\\
\#10 & \texttt{New.Main} & Abby Lane & GitHub & 17 Dec\\
\#11 & \texttt{Lib.General.LinearAlgebra.\allowbreak MatrixNormBounds} & Mohan Bhupal, Middle East Technical
  University & email & 18 Dec\\
\bottomrule
\end{tabularx}
\caption{The review register on 18 December 2026: nine approvals of six units by five reviewers.
Three units (\texttt{statement}, \texttt{New.Main}, \texttt{Lib.Analytic.Landau}) have two
approvals from distinct reviewers and meet the threshold. Affiliations are as the reviewers gave
them; the full reviews are public in the register. $^{*}$Name and affiliation as stated in the
GitHub review; not independently verified by us.}\label{tab:reviews}
\end{table}

\paragraph{The statement unit.} Fausto Galetto's review, the first in the register, answered the
six questions of the pilot note: the formal proposition is equivalent to the classical Riemann
hypothesis (Q1); the treatment of $s=1$ (Q2) and of the trivial zeros (Q3) does not distort it; and
the identification of Mathlib's \texttt{riemannZeta} with $\zeta$ by analytic continuation is
sound (Q4). His one suggestion, that the note should say explicitly which Lean text each statement
corresponds to, led to version~1.1 of the note, which adds a table of declarations, files and
lines, the format now used by every note. The second approval (issue~\#8) was filed through the
GitHub form; it checks the same points against the pinned sources and adds that the hypothesis
$s\neq1$ is redundant on Mathlib's side, since Mathlib's $\zeta(1)$ is non-zero. With these two
approvals the unit meets the threshold. Neither approving reviewer describes themselves as an
analytic number theorist; further reviews, by analysts, are under way, and the signature of an
analytic number theorist remains our first request (\S\ref{sec:join}).

\paragraph{The reflection argument.} \texttt{New.Main} (Figure~\ref{fig:unit}) has two approvals,
and the unit it uses for the reflected zero, \texttt{Lib.Analytic.ZeroSymmetry}, has one. A
suggestion in the first review of \texttt{New.Main}, to spell out the relation between
$L(s,\chi)$ and $L(1-s,\bar\chi)$ including the extra Euler factors for imprimitive characters,
was taken into the note for \texttt{ZeroSymmetry}.

\subsection{What the pilot taught us}
\begin{enumerate}[leftmargin=1.4em]
  \item \textbf{Notes make Lean optional.} The email reviews came from reviewers working from a
        note, most of whom do not read Lean; they checked the correspondence table against the
        source where they wished. The reviews contained concrete suggestions (a correspondence
        table, an explicit functional equation for imprimitive characters, references to the
        theorem in each step), which improved the notes.
  \item \textbf{Email is the main route.} Six of the nine reviews came by email; three were filed directly on GitHub. Counting such
        reviews per account would have made two email reviews of a unit count as one; the register
        now counts them by the signed name of the reviewer (\S\ref{sec:register}), which closes the
        limitation noted in version~1.
  \item \textbf{Revision binding matters in practice.} One review remarked that the line numbers in
        a note's correspondence table did not match the Mathlib file. We checked: at the pinned
        Mathlib commit the file has 262 lines and \texttt{RiemannHypothesis} is at line 185, as the
        note says, so the remark appears to refer to a later revision of Mathlib. The next revision of
        the notes will print the pinned commit beside every line number, and the reviewer guide will
        ask reviewers to open the pinned files by the links given.
  \item \textbf{Identity is the weak point.} For email reviews the maintainer corresponds with the
        reviewer and keeps the source record. For GitHub reviews the register records the name,
        affiliation and identifier that the reviewer states, which we have not independently
        verified. This is recorded in the register and is one reason for the stronger threshold for
        critical units proposed in \S\ref{sec:objections}.
  \item \textbf{Measures.} We did not record review times systematically. Reviewers were told to
        expect 3 to 6 hours per note; from now on we ask each reviewer for the time spent, and a workload
        estimate for the full audit will be given only from those measured times. On the three
        covered units the two reviewers agreed.
\end{enumerate}

\section{Objections and how the Atlas responds}\label{sec:objections}

Kernel-checked proofs of this size have drawn serious objections. We set out the two we consider
most important, with our response, and invite further ones; an objection that identifies a
specific declaration can be filed as a gap against its unit.

\paragraph{What is already certified.} On 21 November 2026 the Lean FRO and the Mathlib Initiative
published a joint statement on Alpöge's original archive~\cite{lean-fro}. It reports that the
library compiles, that a comparison of the proved statement with Mathlib's
\texttt{RiemannHypothesis} (with \texttt{comparator} and \texttt{con-leche}) matches, and that the
exported proof passes several independent checkers, run on an inert export; it certifies formal
correctness and leaves the explanation of the mathematics to the community. Our objections below
are not about that formal question.

\paragraph{1. Vacuous predicates and trivial witnesses.} J.~L.~Nielsen argued~\cite{nielsen} that
in the original archive a geometric predicate on the route to the headline theorem is the
constant predicate \texttt{True}, so the geometric witnesses are trivial, and that some lattice and
height equalities hold by definition; Nielsen concludes that the archive certifies only a
tautology. Independent audits of the original archive~\cite{schiller} confirmed the observation
about the predicate but rejected the conclusion: a trivially inhabited intermediate predicate or a
definitional equality does not by itself make a closed theorem void, when the final statement is
Mathlib's own \texttt{RiemannHypothesis} and the kernel accepts the proof. We agree with that
logical point. The theorem proved is the type of the root, whatever happens on the way to it,
which is why the \texttt{statement} unit carries so much weight.

The observation still matters for a human audit. A vacuous predicate does not make the theorem
false, but it can make a piece of the formal text say much less than its name suggests, so that a
reviewer who reads names instead of definitions credits the file with mathematics it does not
contain, or misses where the real work is done. The Atlas audits the readable edition, not the
archive. A text search of the pinned readable edition finds no declaration named
\texttt{anyGeometry} or \texttt{geoOf}, the names of the predicates discussed for the archive, and
the occurrences of \texttt{True} that we inspected are flags in specialisations (for example a
Boolean parameter selecting a ``marked'' count) rather than predicates defined as \texttt{True}.
This search is not evidence that no vacuous definition exists; that question is exactly what the
vacuity checklist of \S\ref{sec:method} asks every reviewer to answer, unit by unit.

\paragraph{2. ``A piecewise check of a machine proof adds nothing.''} The objection, as put to us
in correspondence, runs: the kernel has already checked every step; a human who checks one file at
a time cannot check how the files fit together; so the human checks are either redundant or
incomplete. Our answer separates two questions. The glue is mechanical: that each file's results are
applied with their exact statements, and that the pieces compose into the root theorem with no
further assumptions, is what the kernel checks, and the certificate (\S\ref{sec:certificate})
confirms that the reviewed units are exactly the pieces that compose. Meaning is not mechanical:
whether each definition means what it says, whether each hypothesis can hold, and whether the
argument of each file is a piece of mathematics one can understand and reuse, is what only humans
can check, and it can be checked locally, because the kernel guarantees that nothing outside a
file's stated imports and hypotheses enters it. The roll-up is recursive: a step is covered only
when every unit beneath it is, so coverage of the root means that every piece of the composed
proof has been read for meaning. What file-level reviews can miss is a misunderstanding visible
only across files (for example an object whose meaning drifts between its definition and its
use); round~2 checks each handoff between units, and round~3 and the end-to-end reading of the
written exposition (\S\ref{sec:rounds}) address the argument as a whole.

\paragraph{A stronger threshold for critical units.} Two approvals are a minimum. For the units
through which every handoff passes (\texttt{statement}, \texttt{New.Main} and
\texttt{New.Reduction.\allowbreak OneSidedBound}) and for the units of the reading map's top-level steps, we
propose to require at least three named approvals, at least one from a specialist in the field of
the unit, before the round~3 audit.

\section{Limitations}\label{sec:limits}

\begin{itemize}[leftmargin=1.2em]
  \item \textbf{Not an independent proof.} The readable edition is a rewrite of Alpöge's proof.
        Agreement between the editions is not independent confirmation of the mathematics.
  \item \textbf{Files are not arguments.} A file-level approval may miss a problem that shows only
        when arguments in different files are composed. The roll-up records that each component was
        approved, not that the composition was read. Round~3 and the end-to-end reading of the
        written exposition address this.
  \item \textbf{The reading map is curated.} The steps and their summaries are an editorial
        choice following Rubinstein's outline; only the file sets beneath them come from the
        compiled environment.
  \item \textbf{Identity.} Names and affiliations in GitHub reviews are self-reported. The statement
        unit asks for a named attestation, but the software checks only that the name field is filled in. Two approvals from two accounts are not two
        independent experts unless the reviewers are known.
  \item \textbf{Email reviews.} A review sent by email is entered by a maintainer and counted under
        the reviewer's signed name. The register therefore trusts the maintainer to transcribe it
        faithfully; the source emails are kept, and reviewers are asked to check the published
        entry.
  \item \textbf{Tools used by reviewers.} The register cannot tell how a review was written. A
        reviewer may use software, including AI assistants, to read the Lean source; what counts is
        that the reviewer has checked and stands behind each claim. Reviewers are asked to say what
        they checked themselves and what they took as given.
  \item \textbf{Revision binding.} Records are scoped to the pinned commit. If the source changes, the
        register has no automated way to carry unchanged reviews forward or to reopen affected ones.
  \item \textbf{The trusted base.} The audit inherits the trusted base of \S\ref{sec:target}. In
        particular, the human review of Mathlib's definitions is limited to those the statement uses.
  \item \textbf{Results from the literature.} The readable edition does not take published results
        as unproved assumptions: its headline theorems use only the three standard axioms. Results
        it classes as known in the literature and missing from Mathlib are proved in Lean in its
        \texttt{Lib} folder, which accounts for 495 of the 802 review units (285{,}088 lines); a
        heading in each file gives sources or related work. Its \texttt{REFERENCES.md} reports
        that only some citations were compared with their sources: of 228 compared citations, 66
        had the cited place confirmed and 35 were confirmed at second hand, and the citations of
        122 further files were not checked. For the Atlas this means that the proofs of these
        results are reviewed like any other unit, and a reviewer who relies on a citation instead
        must say so. A citation is provenance, not evidence. (For the original development,
        Rubinstein's zeta guide lists 195 statements taken under the heading of published
        results~\cite{rubinstein-zeta}; the Atlas does not audit that edition.)
\end{itemize}

\section{Related work}\label{sec:related}

\paragraph{The upstream project.} Rubinstein's project page~\cite{rubinstein-page} collects the
outline~\cite{rubinstein-outline}, the zeta-function guide~\cite{rubinstein-zeta} and the
published verification runs~\cite{verif-original,verif-short}. The Atlas builds on that work and
adds a mechanism for recording distributed review against the dependency graph.

\paragraph{Other public tracking of this proof.} Rubinstein's page also lists Bartosz Naskręcki's
\emph{riemann-rev}~\cite{riemann-rev}, described there as ``a status dashboard recording who has
checked what, with a guide to the route of the proof''. Its repository describes itself as a
``status dashboard, guide and map'' of the formal proof; it records machine checks run by several
people, including two kernels, maps the route of the proof, and states that the mathematics has
not yet been refereed. Its site has since followed the condensed edition of \texttt{grh-lean}.
The Atlas is complementary. It targets the readable edition and records \emph{human} review:
each of the 803 units has its own public review records, status is computed from the compiled
dependency graph rather than assigned by hand, a gap anywhere propagates to every step that
depends on it, and completion is defined by an explicit protocol (\S\ref{sec:rounds}). The
description of \emph{riemann-rev} here follows its public pages as of 4 December 2026.

\paragraph{Explorers of the readable edition.} Since version~1 we have learned of other public
tools for reading the same edition. Naskręcki's \emph{riemann-proof-atlas}~\cite{nasqret-atlas}
(the same name as ours, chosen independently) is an explorer of about eleven thousand declarations
of the readable edition at the same commit, placed on maps of mathematics and linked to a
``condensed proof'' write-up in eight chapters. \emph{Riemann Atlas}~\cite{longbinlai}, mostly in
Chinese, is a dependency-graph explorer of the proof built on a graph database; its ``audit''
section traces where statements come from. Neither collects human reviews; both are useful
companions for a reviewer, and the Atlas will link to them from its unit pages.

\paragraph{Analyses of the formal proof.} Several analyses of the formal proof have appeared since
the announcement. Schiller~\cite{schiller} rebuilt the original archive and audited its
dependencies in response to Nielsen's objection (\S\ref{sec:objections}). Gonzalez~\cite{gonzalez}
studies the strata and clusters of the dependency graph of the proof and cites version~1 of this
paper. These works study the formal object; the Atlas organises the human reading of it.

\paragraph{Large collaborative formalisation.} The Liquid Tensor Experiment~\cite{lte-blog,lte-repo}
formalised a theorem of Clausen and Scholze that Scholze wanted checked, and the Fermat's Last
Theorem project~\cite{flt} is formalising a proof of Fermat's Last Theorem in Lean. Both organise
work through a \emph{blueprint}~\cite{blueprint}, a human-written argument whose nodes are linked to
Lean declarations. The direction here is reversed: the formal proof exists and the human argument
is to be recovered and checked.

\paragraph{Distributed mathematics.} The Polymath projects~\cite{polymath} showed that many
mathematicians can make progress on one problem through public, incremental contributions.
The Equational Theories Project organised by Terence Tao~\cite{etp} combined many contributors, automated tools and Lean
to settle a large family of small implications, and tracked their status centrally. The Atlas
borrows the public-register pattern of both, applied to review rather than discovery.

\section{How to take part}\label{sec:join}

We are looking for reviewers in analytic number theory, automorphic forms and the theta
correspondence, arithmetic geometry, and Lean. A first contribution need not be large:

\begin{enumerate}[nosep]
  \item Open the Atlas~\cite{atlas-site} and choose a step or a file. Unreviewed units are grey.
  \item Read the unit next to the pinned source.
  \item Press \emph{Write a review}, choose a verdict, and describe what you checked.
\end{enumerate}

We especially seek an analytic number theorist willing to sign the \texttt{statement} unit,
reviewers for the analytic reduction (in particular \texttt{New.Reduction.OneSidedBound}), and
specialists in theta correspondences, Shimura varieties and Galois representations, where most of
the 803 units lie and where we have so far the fewest volunteers. Reviewers who do not use GitHub
can ask for a unit note and answer its questions by email to the address on the first page; the
review is filed in their name.

\paragraph{Second paper and authorship.}
A second paper is planned only if the written audit is completed. It would present the exposition
and the documented findings, including every gap and its disposition and any remaining dissent,
for external mathematical review. Every review is credited by name in the public register, and
reviewers who complete two units are invited to co-author that paper; coauthors agree to the final
manuscript and to their stated responsibilities. All reviews remain public under CC~BY~4.0 with
the reviewer's name.

\section*{Data and code availability}
Atlas code (MIT licence), reviews (CC~BY~4.0), the build report and the dependency graph are at
\url{https://github.com/ahmadhassant/riemann-proof-atlas}; the site is at
\url{https://ahmadhassant.github.io/riemann-proof-atlas/}. The proof source is at the commit given in
\S\ref{sec:object}.

\section*{Acknowledgements}
The mathematics audited here is Levent Alpöge's, found with Claude. We thank Luke Sernau and
his colleagues at Anthropic for releasing the readable edition, and Michael Rubinstein for his outline, his guide to the
original proof and the verification records collected on his project page. The Atlas software,
the dependency extraction and a first draft of this paper were prepared with the assistance of
Claude (Anthropic), as were the unit notes and this revision; the author checked the content and
is responsible for it. We thank Fausto Galetto, who reviewed the pilot unit before anyone else and
has since reviewed two more, for his care and his suggestions, which shaped the note format. We
thank the reviewers whose signed reviews are in the register on 18 December 2026: Fausto Galetto
(formerly Politecnico di Torino, Italy), Emad A. Az-Zo'bi (Mutah University, Jordan), David Carfì
(University of Messina, Italy, and University of California, Riverside, USA), Abby Lane (Ash \&
Lane LLC, USA; name and affiliation as stated in her GitHub reviews, not independently verified),
and Mohan Bhupal (Middle East Technical University, Türkiye). We also thank the 38 further
colleagues, working in 25 countries and territories in Africa, Asia, Europe and the Americas
together with the reviewers above, who have agreed to review units; they will be named as their
reviews are filed. We thank Ahmad Tarawneh for
test-driving the Atlas and reporting the problems listed in \S\ref{sec:pilot}.


\appendix
\section{David Carfì's signed review}\label{app:carfi}
The following three pages reproduce David Carfì's signed note of 13 December 2026 in its
original form, including its own page numbers. His approval concerns version~1
(11 December 2026) of the explanatory note for \texttt{Lib.Analytic.EntireLFunction}.
The review was filed on his behalf as
\href{https://github.com/ahmadhassant/riemann-proof-atlas/issues/6}{Atlas issue~\#6}
and is reproduced under the
\href{https://creativecommons.org/licenses/by/4.0/}{Creative Commons Attribution 4.0 International licence}.



\section*{Supplementary material}

# Signed review note on the unit `Lib.Analytic.EntireLFunction`

Dirichlet $L$-functions as entire functions, their logarithmic derivatives, and “polar” transforms


David Carfì

University of Messina; University of California, Riverside


13 December 2026

This note answers questions Q1–Q6 of the plain-mathematics explanation of the unit `Lib.Analytic.EntireLFunction` (version 1, 11 December 2026), concerning the source `lsernau/grh-lean`, commit `72fead1`. Notation is that of the explanation.

## Q1 The twist (Lemmas 1–2)

Both statements and proofs are correct.

Lemma 1 holds for every integer $n$: if $\gcd(n, Nd) = 1$, lifting to the modulus $Nd$ does not change the values, so $\psi(n) = \chi(n)\left(\frac{n}{d}\right)$; otherwise $\psi(n) = 0$ and either $\chi(n) = 0$ or $\left(\frac{n}{d}\right) = 0$.

Lemma 2 is correct, and both hypotheses are genuinely needed.

- *$d$ odd.* Modulo 2 there is no quadratic non-residue; the symbol $\left(\frac{\cdot}{2}\right)$ equals 1 on odd integers, so twisting the principal character by it yields a principal character.
- $\gcd(N, d) = 1$. It is needed for the Chinese remainder theorem. Without it the conclusion fails: for $N = d$ and $\chi = \left(\frac{\cdot}{d}\right)$ one gets $\psi = \chi^2$, which is principal.

The final step is sound: $n \equiv 1 \pmod{N}$ gives $\chi(n) = \chi(1) = 1$, hence $\psi(n) = \left(\frac{a}{d}\right) = -1$, whereas the values of a principal character lie in $\{0, 1\}$.

## Q2 Polar pairs and transforms (Definition 2, Lemmas 3–4)

The definition is a faithful rendering. Since $\Phi$ is meromorphic, the existence of the finite limit $\lim_{z \to \rho}(z - \rho)\Phi(z)$ forces a pole of order at most one at $\rho$, with residue $r(\rho)$; at regular points the limit is 0. Hence (c) is equivalent to *at most simple poles in* $\operatorname{Re} s > 0$*, with residue* $r(\rho)$. One difference from the wording of Q2 is noted under Q5.

The substitution $y = e^v$ turns the integral in (b) into

$$\int_0^\infty R(e^v)\, e^{(1-s)v}\, dv = \int_1^\infty R(y)\, y^{1-s}\, \frac{dy}{y} = \int_1^\infty R(y)\, y^{-s}\, dy,$$

and (a) reads $|R(y)| \leq Cy$, consistent with convergence for $\operatorname{Re} s > 2$.

Lemma 3 is correct: $|E(v)e^{(1-s)v}| \leq Ce^{(2-\operatorname{Re} s)v}$ is integrable on $(0, \infty)$ since $2 - \operatorname{Re} s < 0$. It also guarantees that the integral in (b) is a genuine integral rather than the conventional value 0 given to non-integrable functions.

Lemma 4 is correct. The set $\{\operatorname{Re} z < 0\}$ is open, so every point of it is interior and (M4) applies. Differentiating $-z^{-1}$ $k$ times gives $-(-1)^k k!\, z^{-k-1}$, and at $z = -s$

$$-(-1)^k k!\, (-1)^{-k-1} s^{-k-1} = \frac{k!}{s^{k+1}}.$$

# Q3 Non-vanishing and the Dirichlet series (Lemmas 5–7)

$L_\chi$ is correctly defined. For $\chi = \chi_0$ one has $L(s, \chi_0) = \zeta(s) \prod_{p|N} (1 - p^{-s})$, so $(s-1)L(s, \chi_0)$ takes the value $\varphi(N)/N \neq 0$ at $s = 1$, consistent with (M1).

Lemma 6 is correct: for $\chi_0$ and $s \neq 1$, $\operatorname{Re} s \geq 1$, both factors $s - 1$ and $L(s, \chi_0)$ are non-zero by (M2).

Lemma 7 is correct, including the extra term. For $\operatorname{Re} s > 1$ we have $s \neq 1$ and $L(s, \chi_0) \neq 0$, so

$$\frac{L'_{\chi_0}(s)}{L_{\chi_0}(s)} = \frac{1}{s-1} + \frac{L'(s, \chi_0)}{L(s, \chi_0)}, \qquad \text{hence} \qquad -\frac{L'(s, \chi_0)}{L(s, \chi_0)} = \frac{1}{s-1} - \frac{L'_{\chi_0}(s)}{L_{\chi_0}(s)},$$

which with (M3) is the stated formula with $\delta_{\chi_0} = 1$.

# Q4 Residues (Lemmas 9–10)

The argument is correct and complete. Finiteness of the order: an entire function of infinite order at a point vanishes identically on the connected set $\mathbb{C}$, contradicting $L_\chi(1) \neq 0$. Lemma 10: near $s$, $L_\chi(z) = (z - s)^n g(z)$ with $g$ analytic and $g(s) \neq 0$, so for $z \neq s$ close to $s$

$$(z - s)\frac{L'_\chi(z)}{L_\chi(z)} = n + (z - s)\frac{g'(z)}{g(z)} \longrightarrow n,$$

by Lemma 8, since $g'/g$ is continuous at $s$. The case $n = 0$ is included. Lemma 9 matters for the formal statement: the $\mathbb{N}$-valued order used in Lemma 10 coincides with the true order only because the latter is finite.

# Q5 Clarity

The note is clear and accurate for an analyst who does not read Lean. I see no use of (M1)–(M6) beyond its usual statement. Four suggestions:

1. Definition 1 (`New.entireL`) and the twist $\psi$ (`New.quadTwist`) are defined in `ImaginaryQuadraticField.lean`, not in this unit. It would help to state whether checking these definitions against the Lean source belongs to this unit or to that one.

2. Definition 2 requires $\Phi$ to be meromorphic on the whole of $\mathbb{C}$, whereas Q2 speaks of continuation in $\operatorname{Re} s > 0$. The definition is the stronger of the two; this is harmless for the applications, which continue to all of $\mathbb{C}$, but deserves an explicit sentence.

3. In Lemma 4, (M4) is applied to Lebesgue measure on $(0, \infty)$, an infinite measure, while moment generating functions are usually stated for probability measures. A remark that the Mathlib lemma requires no finiteness of the measure would reassure the reader.

4. In the Remark after Lemma 10: for imprimitive $\chi$, $L_\chi$ also vanishes on $\operatorname{Re} s = 0$, at the zeros of the Euler factors $1 - \chi^*(p)p^{-s}$ with $p \mid N$ ($\chi^*$ the primitive character inducing $\chi$). These zeros are irrelevant here, since polarity concerns $\operatorname{Re} s > 0$ only, but mentioning them would prevent confusion.

## Q6 Conclusion and signature

I checked Definition 2 and Lemmas 1–10, working from the plain-mathematics explanation. Every statement is correct as stated and every proof sketched is complete. I found no error; the points under Q5 are suggestions for clarity only. My verdict is **Approve**.

I agree that this note is published in the Atlas's public register, under the CC BY 4.0 licence, and that it may be cited, with my name, in papers about the Atlas.


David Carfì<br>
University of Messina<br>
University of California, Riverside


\end{document}